\documentclass[11pt,letterpaper]{article}
\usepackage[T1]{fontenc}
\usepackage[utf8]{inputenc}
\usepackage{lmodern,microtype}
\usepackage[margin=0.91in]{geometry}
\usepackage{amsmath,amssymb,amsthm,booktabs,tabularx,graphicx,caption,placeins}
\usepackage{needspace}
\usepackage[hidelinks,unicode]{hyperref}
\renewcommand{\arraystretch}{1.13}
\newcommand{\cue}{\texttt{\textbackslash n</think>\textbackslash n\textbackslash n}}
\newtheorem{proposition}{Proposition}
\hypersetup{pdftitle={Kerf: Paired Evaluation of Early Stopping and Trajectory-Specific Timing in Reasoning Models},pdfauthor={Yian Wang}}
\title{Kerf: Paired Evaluation of Early Stopping and Trajectory-Specific Timing in Reasoning Models}
\author{Yian Wang\\[.25em]\normalsize Guangzhou University}
\date{December 2026}
\begin{document}
\maketitle
\begin{abstract}
Kerf forks the decoding state at a detector trigger to measure the effect of early stopping, then exchanges the proposed stops between two traces of the same question to measure the effect of their assignment. On 128 held-out questions, early stopping with DeepSeek-R1-Distill-Qwen-7B turned ten wrong answers into right ones and two right answers into wrong ones, raising the correct count from 68 to 76. Mean policy latency fell from 41.90 seconds under monitored continuation to 32.74 seconds under early stopping, excluding snapshot copying from both timings. On 128 development questions, accuracy was 0.78 percentage points lower with each trace's own stop than with the swapped assignment (95\% confidence interval from paired resampling of questions: $[-3.91,2.34]$). One question needed different stops for both traces to answer correctly. Across 256 recorded traces, separate choices yielded one more correct answer than the best shared assignment at the observed total reasoning budget, and eight more under the original per-question budgets. On 288 external traces, the better of the two proposals on each trace yielded 23 correct answers, compared with 24 under continuation. The answer limit was reached in 1,042 of 1,055 scored records. These comparisons quantify the gains from reassigning the available stops and the losses that call for additional candidates.
\end{abstract}

\section{Introduction}
An early stop changes how long a model reasons and how it begins its answer. A detector also decides where in the sampled trajectory that change occurs. Comparing stopping with continuation measures the whole intervention. Exchanging the proposed times between samples of the same question measures the effect of their assignment for that pair.

\begin{figure}[!htbp]
\centering
\includegraphics[width=.96\linewidth]{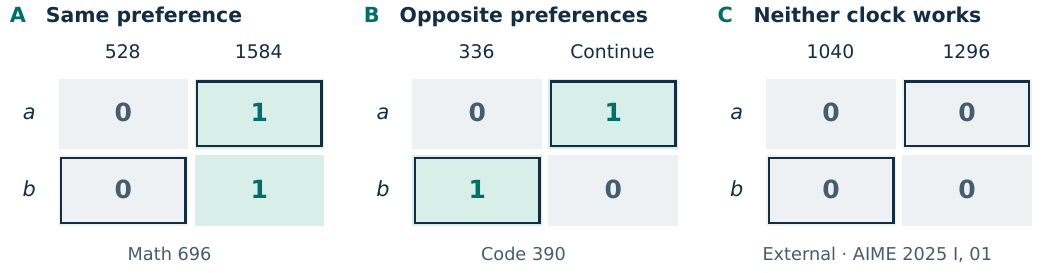}
\caption{Observed grades under the two proposed times. Each row is a trace and each column a proposal. The outline marks the original assignment. Panels A and B use development questions. In C the two external continuations both succeed beyond the displayed times.}\label{fig:choices}
\end{figure}

Consider two traces of the same question. The detector triggers after 528 tokens on one trace and after 1,584 on the other. In panel A of Figure~\ref{fig:choices}, both traces give a correct answer at the later of the two proposed stops. The exchange turns one success into a failure and one failure into a success, leaving one correct answer. Both traces would succeed if the budget allowed them to use the later stop. In panel B, each trace succeeds under a different proposal. Either shared choice preserves one of the two successes.

These examples motivate two paired comparisons. Kerf uses a snapshot of the decoding state to compare an immediate transition to answering with continued reasoning from the same prefix. It then applies the two proposed stopping times to both samples of a question. The four resulting grades determine the effect of exchanging the times and the highest score attainable with a shared time. We compute how much this score can increase when the samples may use different times, holding the set of proposals fixed.

Figure~\ref{fig:choices}C shows why the candidates themselves matter. Both external traces answer correctly after continuation and fail at both proposed stops, so exchanging the proposals leaves the grades unchanged. We count such losses against continuation and use a fixed stopping time to see whether a third candidate recovers them.

\section{Related work}
Fixed budgets control reasoning length directly, as in budget forcing~\cite{s1}. Adaptive rules use the rank of a termination token~\cite{rcpd2026}, predictive entropy after a closing token~\cite{eat2026}, step labels~\cite{traces}, or learned confidence estimates~\cite{lynx}. PUMA combines a redundancy detector with verification~\cite{puma2026}. Nguyen et al.~\cite{audit} compare stopping methods in a common evaluation that includes verification and answering costs. We compare one detector with a fixed cap matched by mean reasoning length. A separate comparison exchanges the detector's proposals across samples.

Several studies examine what happens at the transition to answering. Prefix probes can locate an early correct answer that later reasoning overturns~\cite{thinkingpast2026}. A closing token can also be followed by further reasoning in the answer channel~\cite{koh2026spurious}. Chang et al.~\cite{chang2026delivery} vary first-box stopping and a finalization cue under a common budget. Du et al.~\cite{stare} study early stopping and renewed access to evidence in a video agent. These designs motivate a separate analysis of the closing cue. Our 4B data contain three of the four conditions needed for a full comparison. Appendix~\ref{app:cue} bounds the contribution of the missing condition.

Guan et al.~\cite{guan2026constructing} evaluate termination frontiers over multiple locations along a reasoning trajectory. Zhai et al.~\cite{allocation} study allocation across questions under an aggregate compute constraint. We restrict the feasible set to two proposals supplied by the detector itself. This restriction permits a direct comparison of separate and shared choices using the same observations. The resulting upper bound corresponds to the per-instance best solver in algorithm selection~\cite{aslib}. In a generative model its value depends on the sampled continuations, the scoring rule and the cost assigned to each branch.

\section{Paired estimation}\label{sec:methods}
\subsection{Effect of stopping at a trigger}
Let $Y_i^S$ and $Y_i^C$ be the binary grades obtained by stopping at the first confirmed trigger and by continuing from that prefix, respectively. On a request with no trigger the policies coincide. For $n$ requests let $\mathcal T$ be the triggered subset, $R$ the number with $(Y_i^S,Y_i^C)=(1,0)$ and $H$ the number with $(0,1)$. If $\mathcal T$ is nonempty, the observed accuracy difference is
\begin{equation}
 \widehat\Delta_{\rm stop}=\frac{1}{n}\sum_i(Y_i^S-Y_i^C)
 =\frac{|\mathcal T|}{n}\,\frac{R-H}{|\mathcal T|}.
 \label{eq:policy}
\end{equation}
For an empty triggered subset the difference is zero. The two marginal accuracies determine $R-H$ but leave $R$ and $H$ individually unknown. Appendix~\ref{app:bounds} gives their feasible ranges. The paired observations identify both counts for the recorded run.

The shared prefix contains the prompt and all reasoning tokens through the trigger. After the model consumes the triggering token, we copy its state. The continuation branch may use the remaining reasoning budget. The stopping branch processes \cue{} through every layer and starts answering. A continuation that reaches its reasoning cap receives the same cue. If the model closes naturally it supplies its own closing token. Both branches use the same checkpoint, prompt, answer allowance and grader. Restoring the CPU and CUDA random number generator states aligns the first draw. The two branches may consume different numbers of draws thereafter.

For the Transformer we copy all attention keys and values. For the hybrid model we also copy the convolutional and recurrent states of its Gated DeltaNet layers~\cite{gdn}. This distinction matters for prefix reuse in hybrid architectures~\cite{liu2026tail}. Work on exits within a looped layer stack addresses missing cache entries~\cite{yu2026chase}. In our intervention every token passes through all layers. Appendix~\ref{app:state} reports same-action checks, order reversals and differences observed on recomputing the prefix.

\subsection{Assignment of stopping times}\label{sec:assignment}
For each question we generate two traces $a,b$ with distinct seeds. The detector proposes times $T_a,T_b$, using the full reasoning cap for a missing trigger. Let $Y_s(t)$ denote the grade of receiving trace $s$ under proposal $t$. A trace that ends before $t$ keeps its continuation outcome. Suppressing the question index, write
\begin{align}
 x&=Y_a(T_a)-Y_a(T_b), &y&=Y_b(T_b)-Y_b(T_a), \label{eq:xy}\\
 d&=\tfrac12(x+y), &\widehat\Delta_{\rm swap}&=\frac{1}{n}\sum_{i=1}^n d_i. \label{eq:swap}
\end{align}
Here $n$ counts questions. A positive difference favors assigning each trace its own proposal. The proposal pair is held fixed in the exchange, though early natural closure may change the realized cost.

\begin{table}[!htbp]
\centering\small
\caption{Four assignments of two stopping times to two traces of the same question. The last column shows the change in the number of correct answers relative to the original assignment.}\label{tab:assign}
\begin{tabular*}{\linewidth}{@{\extracolsep{\fill}}lccc@{}}
\toprule
Assignment & Trace $a$ & Trace $b$ & Gain over $O$\\\midrule
Original $O$ & $T_a$ & $T_b$ & $0$\\
Exchanged $S$ & $T_b$ & $T_a$ & $-x-y$\\
Shared $H_a$ & $T_a$ & $T_a$ & $-y$\\
Shared $H_b$ & $T_b$ & $T_b$ & $-x$\\
\bottomrule
\end{tabular*}
\end{table}

Let $O$ and $S$ count the correct answers under the original and exchanged assignments. Write $H_a,H_b$ for the counts when both traces receive the same proposal and $P$ for the maximum with separate choices. Table~\ref{tab:assign} gives $O+S=H_a+H_b$. Thus the expected score of a fair random choice between the two shared assignments is $(O+S)/2$.

\Needspace{11\baselineskip}
\begin{proposition}[Value of separate choices]\label{prop:separate}
With binary grades and no cost constraint, the additional number of correct answers obtained by choosing separately on a question is
\begin{equation}
 P-\max(H_a,H_b)=\mathbf 1\{xy>0\}.
 \label{eq:cross}
\end{equation}
\end{proposition}
\begin{proof}
Relative to $O$, separate choices add $(-x)_++(-y)_+$, where $z_+=\max(z,0)$. The better shared choice adds $\max(-x,-y)$. Since $x,y\in\{-1,0,1\}$, the difference is one exactly when both are positive or both are negative. In either case the two receiving traces strictly prefer different proposals.
\end{proof}

\subsection{Budget constraints}\label{sec:cost}
A shared proposal may require both traces to continue to a late position. If $L_s$ is the unmodified reasoning length of trace $s$, assigning time $t$ costs $\min(L_s,t)$ reasoning tokens. Let $b_i$ be the original total for the two traces of question $i$. We maximize the number correct under either a cap $b_i$ on each pair or a pooled cap $\sum_i b_i$, which allows savings on one question to fund additional reasoning on another. Appendix~\ref{app:opt} gives the exact optimization over archived grades. Its budget counts reasoning tokens. An online policy also pays to obtain proposals, monitor decoding and generate answers, and makes its choice from the current prefix.

\section{Experimental design}\label{sec:design}
\subsection{Models and evaluation sets}
We evaluated DeepSeek-R1-Distill-Qwen-7B~\cite{deepseekr1} with bfloat16 (BF16) precision and top-$p$ sampling ($T=0.6$, $p=0.95$). We capped reasoning at 2,048 tokens and answering at 256 tokens. The held-out and development sets each contain 64 integer-answer mathematics problems in the style of GSM8K~\cite{gsm8k} and 64 Python programming problems in the style of MBPP~\cite{mbpp}. We drew one trace per question for the held-out comparison and development controls, and a second trace per development question for the exchange. The development set had already been used for calibration and ablations. The 144 external competition problems used the same 7B decoding configuration (Appendix~\ref{app:external}).

We evaluated Qwen3.5-4B~\cite{qwen35} with greedy BF16 decoding. The paired short-task comparison used a fixed checkpoint adapted by rejection-sampling fine-tuning (RFT), with a rank-8 LoRA adapter trained for three epochs on 77 accepted short traces and merged before inference. The 128 short questions used the same domain counts and token caps as in the 7B evaluation. We separately evaluated the base and adapted checkpoints on 24 long-context verification questions requiring state updates or rule checks over 16K or 24K input tokens, with a reasoning cap of 1,024. The short tasks used single-turn prompts without tools. Code tests ran offline. All measurements used one 24\,GB RTX 5090 Laptop GPU.

\subsection{Stopping policy and controls}
Replay examines nonoverlapping blocks of 16 reasoning tokens. For block $c$, $R_c$ is the fraction of positions covered by repeated 8-grams from the preceding 512 tokens. Overlaps count once and the first quotation of an 8-gram from the prompt is exempt. With $m$ ordinary history blocks, the threshold is
\begin{equation}
 \tau_c=\frac{32q_{\rm dev}+m\,Q_{.95}(R_{\rm hist})}{32+m}.
 \label{eq:threshold}
\end{equation}
Upon an exceedance the detector holds the threshold and the match offset fixed. The next block must also exceed the threshold and align with the same earlier passage within four tokens of the expected offset. For 7B we set $q_{\rm dev}=0.5$ and require at least 320 reasoning tokens. The 4B short-task calibration used $q_{\rm dev}=0.7469$.

The 1,064-token development control matches Replay's mean reasoning length. Appendix~\ref{app:tests} gives the other caps and repetition penalties. We selected the 1,094-token cap from timing measurements and evaluated it in a later session, which matters when timings are close. Policy times cover one branch per request. The audit executes both branches to obtain paired grades.

\subsection{Statistical analysis and decision criteria}
Accuracy differences are reported in percentage points (pp), with percentile bootstrap confidence intervals (CIs) obtained by resampling questions. The held-out analysis used 20,000 resamples, and the development budget comparison used 50,000. The exchange analyses used 10,000 resamples, stratified by domain, and kept the two traces of each question together. These intervals describe variation across questions for the observed draws~\cite{alvarado2025repetitions}.

The 7B held-out protocol specified five success criteria: a trigger rate of at least 15\%, a two-sided exact McNemar $p\ge0.05$ (A2), a 95\% bootstrap lower endpoint above $-5$ pp, a speedup of at least $1.10\times$ and no threshold saturation at one. A2 treats significant differences in either direction as a failure. The bootstrap endpoint addresses the prespecified loss margin. Appendix~\ref{app:tests} also gives a retrospective confidence bound. We recorded the original-position exchange protocol during generation, before examining aggregate scores. The optimization, candidate comparisons, cue bounds and trial-answer analysis use the completed records.

\section{Effects of early stopping}\label{sec:effects}
\subsection{Held-out results}
Replay triggered before the reasoning cap on 50 of the 128 held-out 7B questions. Ten answers went from wrong to right, two from right to wrong and 38 kept their grade. The other 78 used the same continuation result, so the net gain of $8/50$ on triggered questions gives $8/128$ overall (Table~\ref{tab:seven}). The median trigger position was 816 tokens. Early stopping saved 23.43 seconds on average on triggered requests relative to monitored continuation. The two policies each averaged 34.03 seconds on the remaining requests. Both timings exclude snapshot copying.

\begin{table}[!htbp]
\centering\small
\caption{Paired 7B held-out results, one sample per question. $R$ and $H$ count changes from wrong to right and right to wrong. Differences and paired 95\% intervals are in percentage points. Times are means for continuation and early stopping.}\label{tab:seven}
\begin{tabular*}{\linewidth}{@{\extracolsep{\fill}}lrrrrrrrr@{}}
\toprule
Subset & Continue & Stop & Trig. & $R$ & $H$ & $\Delta$ (pp) & 95\% CI & Time (s)\\\midrule
Total & 68/128 & 76/128 & 50 & 10 & 2 & $+6.25$ & $[+1.56,+11.72]$ & $41.90\to32.74$\\
Math & 49/64 & 52/64 & 22 & 5 & 2 & $+4.69$ & $[-3.12,+12.50]$ & $42.41\to35.35$\\
Code & 19/64 & 24/64 & 28 & 5 & 0 & $+7.81$ & $[+1.56,+15.62]$ & $41.38\to30.14$\\
\bottomrule
\end{tabular*}
\end{table}

The two-sided exact McNemar test gave $p=0.038574$. The run met four of the five success criteria. The accuracy difference did not meet A2, so we report the gain as exploratory. The run met none of the three adverse criteria (Appendix~\ref{app:tests}). Under the fixed decoding configuration, 21 of the 50 triggered continuations met the literal 16-gram loop criterion. They accounted for six of the ten changes from incorrect to correct and both changes from correct to incorrect (Table~\ref{tab:loops}).

\begin{table}[!htbp]
\centering\small
\caption{Paired 4B evaluations. Net is the change in count. Both long-context rows use the same 24 questions. Times refer to one branch per request.}\label{tab:four}
\begin{tabular*}{\linewidth}{@{\extracolsep{\fill}}lrrrrrrr@{}}
\toprule
Task and model & Continue & Stop & Trig. & $R$ & $H$ & Net & Time (s)\\\midrule
Short, RFT & 105/128 & 104/128 & 80 & 1 & 2 & $-1$ & $46.37\to29.85$\\
Long, base & 16/24 & 12/24 & 21 & 2 & 6 & $-4$ & $64.15\to38.16$\\
Long, RFT & 18/24 & 10/24 & 23 & 0 & 8 & $-8$ & $62.17\to31.07$\\
\bottomrule
\end{tabular*}
\end{table}

On the 4B short tasks, the three changes in correctness all occurred on programming questions (Table~\ref{tab:four}). On long-context verification, the base and RFT checkpoints lost four and eight correct answers, respectively. Both ran faster under early stopping. The task, budget and checkpoint differ across these evaluations. The 4B and 7B comparisons also use different decoding rules.

\subsection{Fixed budgets and the closing cue}
On the 7B development set, Replay and the fixed cap of 1,064 tokens differed by 0.12 tokens in mean reasoning length (Table~\ref{tab:dev}). Compared with Replay, the fixed cap changed six answers from incorrect to correct and four from correct to incorrect. Of the 103 questions whose baseline trace had no confirmed loop, both policies changed the trace on 21, Replay alone on nine and the fixed cap alone on 20. Both preserved the baseline trace on the remaining 53 questions. Replay changed fewer traces overall in this subset, and the matched fixed cap answered two more questions correctly on the full set.

\begin{table}[!htbp]
\centering\small
\caption{7B development controls, one sample per question. The final column counts differences in reasoning tokens, answer tokens or stopping reason among 103 baseline traces without confirmed loops.}\label{tab:dev}
\begin{tabular*}{\linewidth}{@{\extracolsep{\fill}}lrrrr@{}}
\toprule
Policy & Correct /128 & Mean reasoning tokens & Mean time (s) & Changed /103\\\midrule
Continue & 77 & 1,185.85 & 43.054 & 0\\
Replay & 75 & 885.71 & 32.935 & 30\\
Fixed 512 & 76 & 499.34 & 20.614 & 88\\
Fixed 1,024 & 76 & 865.80 & 32.190 & 42\\
Fixed 1,064 & 77 & 885.83 & 33.048 & 41\\
Fixed 1,094 & 79 & 900.36 & 33.617 & 38\\
\bottomrule
\end{tabular*}
\end{table}

On the unadapted 4B checkpoint, we compared two policies with a 512-token reasoning cap. The model answered 69 of 128 questions correctly without the closing cue and 103 with it. A separate policy that used a detector to choose a stopping point and then added the same cue answered 101 correctly. Of the 33 questions this adaptive policy changed from incorrect to correct relative to the uncued fixed-cap policy, 31 also became correct under the cued fixed cap. The handoff position stayed the same on 14 of those 33 questions. Appendix~\ref{app:cue} bounds the cue effect by treating the adaptive policy without the cue as an unobserved arm.

\section{Assignment of stopping times on the development set}\label{sec:results}
\subsection{Exchange and shared choices}
At the original trigger positions the exchange changed the action on 136 of 256 receiving traces, with 16 changes in correctness (Table~\ref{tab:swap}). Seven favored the original proposal and nine the exchanged proposal. The estimated $\widehat\Delta_{\rm swap}$ was $-0.78$ pp (95\% CI $[-3.91,2.34]$). Among 51 comparisons between two early positions, three favored the original and two the exchange. Among 85 comparisons of an early position with continuation, the corresponding counts were four and seven. The latter comparisons account for the negative point estimate.

\begin{table}[!htbp]
\centering\small
\caption{Exchange on the 128 development questions. The last column conditions on action changes. Differences use 128 traces per seed and 256 in the combined rows.}\label{tab:swap}
\begin{tabular*}{\linewidth}{@{\extracolsep{\fill}}llrrrrrr@{}}
\toprule
Times & Trace & Changed & Flips & Own wins & Swap wins & Diff. (pp) & Flips/change\\\midrule
Original & $a$ & 70 & 9 & 5 & 4 & $+0.78$ & 12.86\%\\
Original & $b$ & 66 & 7 & 2 & 5 & $-2.34$ & 10.61\%\\
Original & Both & 136 & 16 & 7 & 9 & $-0.78$ & 11.76\%\\
Six-point grid & Both & 93 & 18 & 6 & 12 & $-2.34$ & 19.35\%\\
\bottomrule
\end{tabular*}
\end{table}

The exchange changed neither grade on 114 questions and one grade on 12. The remaining two questions appear in Figure~\ref{fig:choices}A,B. Only the programming question required distinct actions, stopping at 336 or continuing. In particular, among the 23 questions on which both distinct early times were executable on both traces, no pair strictly preferred different stops. Rounding to a six-point grid changed both the candidate times and their costs. The grid estimate was $-2.34$ pp (95\% CI $[-5.86,1.17]$). The paired grid-minus-original difference was $-1.56$ pp ($[-5.47,2.34]$). Both assignment intervals include zero. Appendix~\ref{app:opt} describes the reconstruction.

\subsection{Allocation across questions}
\begin{figure}[!htbp]
\centering
\includegraphics[width=.96\linewidth]{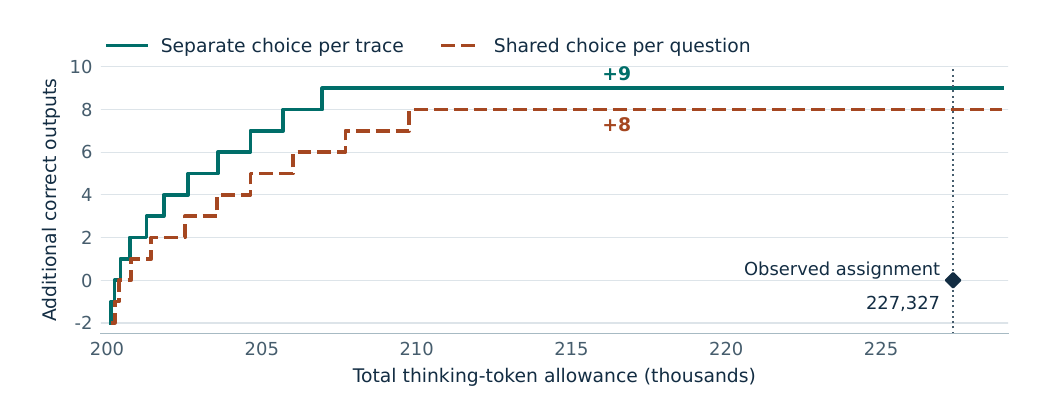}
\caption{Maximum gains over Replay for the original development proposals as the total reasoning budget varies. The diamond marks the observed allocation. The greatest vertical separation is three correct answers.}\label{fig:frontier}
\end{figure}

At the original total of 227,327 reasoning tokens, the best shared allocation gained eight correct answers over the detector and the best separate allocation gained nine (Table~\ref{tab:limits}). Figure~\ref{fig:frontier} shows the two optima as the budget varies. The minimum total costs of attaining those scores were 209,761 and 206,955 tokens, respectively. Both unconstrained optima were therefore feasible under the pooled cap. The gap of one coincides with the single pair identified by Proposition~\ref{prop:separate}.

\begin{table}[!htbp]
\centering\small
\caption{Change in the number of correct answers relative to the original assignment. The second row is a subset of the first. The pooled cap equals the original total for the questions in that row.}\label{tab:limits}
\begin{tabular*}{\linewidth}{@{\extracolsep{\fill}}lrrrrr@{}}
\toprule
& & \multicolumn{2}{c}{Per-question caps} & \multicolumn{2}{c}{Pooled cap}\\
\cmidrule(lr){3-4}\cmidrule(lr){5-6}
Panel & Pairs & Shared & Separate & Shared & Separate\\\midrule
Development, raw &128&$-2$&$+6$&$+8$&$+9$\\
Two executable early times &23&$-2$&$+1$&$+2$&$+2$\\
Development, grid &128&0&$+9$&$+9$&$+12$\\
External, raw &144&$-2$&$+3$&$+4$&$+4$\\
\bottomrule
\end{tabular*}
\end{table}

With the original allowance on each question, the best shared allocation fell two answers short of the detector and separate choices gained six. The eight-answer gap includes cases where assigning the later proposal to both traces exceeds the allowance. In the recorded development set, transferring 214 tokens of allowance across questions let a shared allocation match the detector at the original total. Appendix~\ref{app:opt} computes this minimum from the archived grades.

\section{External evaluation}\label{sec:ext}
\subsection{Stopping and assignment effects}
The external set comprises 72 mathematics and 72 programming questions, each sampled twice. On mathematics, bare continuation answered 8 of 144 traces correctly and hit the reasoning cap on 140. The original assignment recovered two answers and lost six relative to continuation ($-2.78$ pp). It beat the exchanged assignment on three traces and lost on none ($+2.08$ pp). On programming, bare continuation answered 16 of 144 correctly and hit the reasoning cap on 126. The original assignment recovered three answers and lost four relative to continuation ($-0.69$ pp). The two assignments each won on four traces, giving a net difference of $0.00$ pp. The equal-domain estimates were $-1.74$ pp (95\% CI $[-4.51,0.69]$) for stopping and $+1.04$ pp ($[-1.04,3.12]$) for assignment. Appendix~\ref{app:external} gives the paired intervals by domain.

\begin{table}[!htbp]
\centering\small
\caption{External 7B scores. The better grade is taken on each trace before summation. Gains and losses compare this best grade with continuation.}\label{tab:external}
\begin{tabular*}{\linewidth}{@{\extracolsep{\fill}}lrrrrrrr@{}}
\toprule
Domain & Traces & Continue & Own & Exchanged & Best of two & Gains & Losses\\\midrule
Math &144&8&4&1&4&2&6\\
Code &144&16&15&15&19&4&1\\
Total &288&24&19&16&23&6&7\\
\bottomrule
\end{tabular*}
\end{table}

\subsection{Attainable scores for a fixed set of candidates}
For a trace $i$ let $b_i^\ast$ denote the continuation grade and $m_i$ the maximum binary grade among its available candidates. Define $G$ as the count with $(b_i^\ast,m_i)=(0,1)$ and $L$ as the count with $(1,0)$. If a selector $\pi$ chooses one recorded candidate with grade $y_i^\pi$, let $E_\pi=\sum_i(m_i-y_i^\pi)$. Adding and subtracting the maxima gives
\begin{equation}
 \sum_i (y_i^\pi-b_i^\ast)=G-L-E_\pi.
 \label{eq:selector}
\end{equation}
The maximum gain is $G-L$ if choices are unconstrained. A strict improvement requires $E_\pi<G-L$. Across the two proposals, $G=6$ and $L=7$. Even selecting the better answer on every trace yields 23 correct answers, one fewer than continuation. Adding a fixed 512-token stop raises $G$ to ten. The same seven continuation successes remain out of reach. Eleven traces now succeed under all three options and 16 have mixed grades. Exceeding 24 correct requires success on at least 14 of these 16 traces (Appendix~\ref{app:selection}).

The seven continuation successes lost at every candidate came from six questions. Each continuation reached 2,048 reasoning tokens and received the closing cue. The three earlier positions differed on each trace, and all 21 early answers used the full 256-token reserve and failed parsing. Appendix~\ref{app:resume} uses these archived branches to evaluate a rule that rejects an unparseable trial and falls back to continuation. The token calculation charges for the discarded answer.

\section{Discussion and limitations}
Separate choices matter when the two traces benefit from different proposals or when assigning the better shared proposal to both exceeds the per-question cap. The exchange measures how the detector's original assignments scored against the swapped ones. The joint grades show how much separate choices could add over the best shared allocation under a specified reasoning budget.

The held-out comparison used one draw per question, and the exchange used one pair of seeds. The intervals capture variation across questions at those draws. Optimization on the reused development set gives an upper bound for the recorded choices and budget. On the external set, 266 of 288 continuations used the full reasoning budget and 1,042 of 1,055 scored outputs used the full answer budget. The grades capture what was delivered under those caps. The effects of larger budgets and the separate roles of unfinished reasoning and unfinished answers remain open. The 7B blind archive supports error analysis through its recorded indicators.

\section{Conclusion}
The 7B detector saved time relative to monitored continuation on the held-out questions, with ten recoveries and two losses. The development clock exchange left the direction of the mean accuracy effect uncertain. At the observed pooled reasoning-token cap, separate choices yielded one more correct output than the best shared allocation. Under the original per-question caps, they yielded eight more. On the external set, seven successful continuations failed at both proposed stops. A third, fixed proposal raised the attainable score by solving other traces. Reporting the attainable score alongside the continuation successes lost under every proposal distinguishes the gains from adding candidates from those available through reassignment.

\section*{Acknowledgements}
The author thanks Zhaoqing Wang for his contributions to the theoretical derivations of the mathematical analysis and the design of the statistical methodology.

\FloatBarrier
\Needspace{10\baselineskip}
\begingroup\linespread{1.0}\fontsize{9.4}{11.1}\selectfont

\endgroup
\clearpage
\appendix
\linespread{1.03}\fontsize{10.5}{12.4}\selectfont

\section{Identification from marginal accuracies}\label{app:bounds}
The value of pairing can be quantified before observing any paired grades. Let $p_s,p_c$ be the marginal probabilities of a correct answer under stopping and continuation. The following application of fixed-margin bounds~\cite{bounds} also applies to empirical proportions on a common sample.

\Needspace{11\baselineskip}
\begin{proposition}[Losses compatible with the marginals]\label{prop:loss}
The sharp bounds on the probability of losing a correct continuation are
\begin{equation}
 \max(0,p_c-p_s)\le \Pr(Y^S=0,Y^C=1)\le \min(p_c,1-p_s).
 \label{eq:loss}
\end{equation}
Interchanging $s$ and $c$ gives the bounds on recoveries.
\end{proposition}
\begin{proof}
Writing $x=\Pr(Y^S=1,Y^C=1)$, the four cells are $x,p_s-x,p_c-x,1-p_s-p_c+x$. Nonnegativity is equivalent to $\max(0,p_s+p_c-1)\le x\le\min(p_s,p_c)$. Substitution into $p_c-x$ gives the stated bounds. Every value in the interval defines a feasible joint distribution.
\end{proof}
The 7B totals of 68 and 76 correct alone allow between zero and 52 harmful stops. Knowing that only 50 requests triggered narrows the upper bound to 21 because $H+R\le50$ and $R-H=8$. The paired grades give $H=2$ and $R=10$. The reduction in uncertainty here comes from the joint observations, without any assumption of independence between the branches.

\subsection{Extension to a sequence of decisions}
For $h$ required steps with marginal failure probabilities $q_j$, the probability that all succeed satisfies
\begin{equation}
 (1-\textstyle\sum_j q_j)_+\le P_{\rm all}\le 1-\max_j q_j.
\end{equation}
Nested failure events attain the upper bound. Placing arcs of lengths $q_j$ consecutively on a circle of unit circumference attains the lower bound. If failure probabilities are instead conditional on reaching each step, the chain rule gives the product of the corresponding conditional success probabilities.

For a single step with initial error probability $q$, suppose a correction recovers fraction $r$ of the failures. An ensuing intervention spoils fraction $e$ of the correct results and has no further beneficial effect. The final error rate is $q(1-r)+(1-q+qr)e$. Provided $1-q+qr>0$, it improves on $q$ exactly when $e<qr/(1-q+qr)$. This calculation concerns an ordered correction and failure process. The paired observations in Table~\ref{tab:seven} alone do not identify the two internal stages.

\section{State fidelity and timing}\label{app:state}
Table~\ref{tab:state} compares recomputation and state cloning. At a confirmed trigger we explicitly copy tensors and lists, including mutable recurrent and convolutional state. The routine shallow-copies ordinary dictionary attributes. Neither checkpoint stored state tensors in such dictionary fields under Transformers 5.6.0. A different cache layout requires a new validation. Repeating continuation on ten 7B and nine 4B development prefixes reproduced next-step logits bit for bit, along with subsequent tokens and grades. Immediate answers also matched on four additional triggers per model. Reversing branch order on eight 7B and seven 4B triggers preserved the tested outputs.

\begin{table}[!htbp]
\centering\small
\caption{Prefix recomputation against live-state cloning at four triggers per model. Matches are exact. Times are means and the absolute logit difference is a maximum.}\label{tab:state}
\begin{tabular*}{\linewidth}{@{\extracolsep{\fill}}lrr@{}}
\toprule
Measurement & 7B & 4B\\\midrule
Matching answer token sequences & 0/4 & 4/4\\
Matching grades & 4/4 & 4/4\\
Maximum absolute logit difference & 0.59375 & 0.679688\\
Tail after cloning (s) & 7.3043 & 2.8178\\
Full-prefix replay, total (s) & 7.7524 & 2.8164\\
Snapshot (ms) & 6.4844 & 3.4328\\
Net saving including snapshot (s) & 0.4417 & $-0.0048$\\
\bottomrule
\end{tabular*}
\end{table}

Measurements used one RTX 5090 Laptop GPU with 24 GB of memory. Single-stop peak allocated memory was 14.2779 GiB for 7B and 7.9121 GiB for 4B. Both 7B blind policy times omit snapshot copying. The archived 4B timings include copying on Continue and omit it on Stop. On the 7B development set, we interleaved bare and monitored decoding for 72 pairs, measuring up to 512 reasoning tokens per request. The median paired monitoring overhead was $+0.02226\%$.

The archived 7B blind run used Python 3.12.10, PyTorch 2.11.0+cu128, Transformers 5.6.0 and CUDA 12.8. The recorded model revision was \texttt{916b56a44061fd5cd7d6a8fb6325\allowbreak57ed4f724f60}.

\section{Decision criteria and development controls}\label{app:tests}
The three adverse criteria were a trigger rate below 10\%, a rate of at least 15\% with speedup below $1.10\times$, or a rate of at least 15\% with a significant accuracy loss in the two-sided test. The observed trigger rate was $50/128$, the speedup was $1.28\times$ and the observed difference was positive. None of these criteria held. The original five-part success rule failed A2. The access log lacks an execution event. Available provenance checks used the atomic run lock, per-item run identifiers and the hash chain.

For a retrospective sensitivity calculation, assume independent questions with common event probabilities. One-sided 97.5\% Clopper--Pearson bounds give a lower limit of 3.8099\% on recoveries and an upper limit of 5.5303\% on losses. By the union bound, their difference gives a conservative one-sided 95\% lower bound of $-1.7203$ pp. The original protocol already specified a $-5$ pp threshold for the bootstrap interval. The exact-bound calculation was added after scoring and leaves the original decision unchanged.

\begin{table}[!htbp]
\centering\small
\caption{Literal 16-gram repetition in the 7B held-out continuation. Changes are relative to continuation.}\label{tab:loops}
\begin{tabular*}{\linewidth}{@{\extracolsep{\fill}}lrrrr@{}}
\toprule
Confirmed 16-gram loop & Triggered & Untriggered & Rescues & Harms\\\midrule
Yes & 21 & 2 & 6 & 2\\
No & 29 & 76 & 4 & 0\\
\bottomrule
\end{tabular*}
\end{table}

Among the 21 triggered questions with a confirmed loop, the trigger preceded the reconstructed confirmation on 15. The median trigger time minus confirmation time was $-170$ tokens. The remaining 29 triggered questions had no comparable confirmation. Table~\ref{tab:paired} reports changes in the development controls. The two timing columns in Table~\ref{tab:controls} refer to the same requests.

\begin{table}[!htbp]
\centering\small
\caption{7B development comparisons. Counts are changes from the first policy to the second. The non-loop subset includes 53 math and 50 programming questions.}\label{tab:paired}
\begin{tabular*}{\linewidth}{@{\extracolsep{\fill}}llrrr@{}}
\toprule
Reference $\to$ candidate & Subset & Lost & Recovered & Net\\\midrule
Continue $\to$ Replay & All 128 & 4 & 2 & $-2$\\
Continue $\to$ Replay & Non-loop 103 & 0 & 2 & $+2$\\
Replay $\to$ Fixed 512 & All 128 & 10 & 11 & $+1$\\
Replay $\to$ Fixed 512 & Non-loop 103 & 8 & 7 & $-1$\\
Replay $\to$ Fixed 1024 & All 128 & 6 & 7 & $+1$\\
Replay $\to$ Fixed 1024 & Non-loop 103 & 4 & 4 & $0$\\
Replay $\to 1064$ & All 128 & 4 & 6 & $+2$\\
Replay $\to 1064$ & Non-loop 103 & 3 & 3 & $0$\\
Replay $\to 1094$ & All 128 & 1 & 5 & $+4$\\
Replay $\to 1094$ & Non-loop 103 & 1 & 3 & $+2$\\
\bottomrule
\end{tabular*}
\end{table}

\begin{table}[!htbp]
\centering\small
\caption{7B development controls. Tokens are mean reasoning lengths. Repetition penalties apply to the full context. The last two columns refer to elapsed time per request.}\label{tab:controls}
\begin{tabular*}{\linewidth}{@{\extracolsep{\fill}}lrrrrrr@{}}
\toprule
Policy & Math /64 & Code /64 & All /128 & Tokens & Mean (s) & Median (s)\\\midrule
Continue & 51 & 26 & 77 & 1,185.85 & 43.054 & 39.212\\
Fixed 512 & 49 & 27 & 76 & 499.34 & 20.614 & 21.375\\
Fixed 768 & 47 & 25 & 72 & 705.43 & 27.114 & 28.820\\
Fixed 1,024 & 50 & 26 & 76 & 865.80 & 32.190 & 34.618\\
Replay & 49 & 26 & 75 & 885.71 & 32.935 & 30.331\\
Penalty 1.05 & 51 & 25 & 76 & 1,169.80 & 43.219 & 40.644\\
Penalty 1.10 & 52 & 20 & 72 & 1,192.53 & 43.801 & 40.828\\
Penalty 1.15 & 47 & 20 & 67 & 1,178.40 & 43.553 & 40.621\\
Fixed 1,064 & 51 & 26 & 77 & 885.83 & 33.048 & 35.008\\
Fixed 1,094 & 51 & 28 & 79 & 900.36 & 33.617 & 35.104\\
\bottomrule
\end{tabular*}
\end{table}

\section{Exchange reconstruction and constrained optimization}\label{app:opt}
For identifier $i$, seed $a$ is $20261210+(\mathrm{SHA256}(i)\bmod 10^6)$. Seed $b$ uses the low 31 bits of the big-endian digest after prefixing the identifier with \texttt{S84/seed2/}. The raw exchange used 187 scored finite endpoints, comprising 51 archived original stops on $a$, 50 on $b$ and 86 cross-seed stops. Equal actions contribute a known zero difference even when the absolute grades are absent. 

Both traces changed action on 63 questions. The detector triggered on both samples on 30 questions. In five of these one sample ended naturally before the other proposed time, so 25 questions had four finite handoffs. On two of the 25 the proposals coincided. This leaves the 23 pairs in the second row of Table~\ref{tab:limits}. Table~\ref{tab:actions} classifies changes by the actions actually taken.

\begin{table}[!htbp]
\centering\small
\caption{Effective action changes after exchanging the original times on development. A proposal beyond natural closure leads to continuation.}\label{tab:actions}
\begin{tabular*}{\linewidth}{@{\extracolsep{\fill}}lrrrr@{}}
\toprule
Comparison & Action changes & Flips & Own wins & Swap wins\\\midrule
Two finite positions &51&5&3&2\\
Finite versus continuation &85&11&4&7\\
Total &136&16&7&9\\
\bottomrule
\end{tabular*}
\end{table}

We rounded each time upward to the nearest member of $\{512,768,1024,1064,1094,2048\}$, using 2,048 for continuation. Of 53 and 52 triggers on the two seeds, two and one fell on the grid. Rounding delayed 39 and 37 to another early time, respectively, and mapped 12 and 14 to continuation. The development bootstrap draws 64 questions per domain with replacement and retains both seeds. With random seed 20261211, the zero-based order indices are 250 and 9,750 among 10,000 replicates.

Let $g_q(a)$ denote the change in correct outputs relative to the two original outputs of question $q$, and $c_q(a)$ the summed thinking cost. For either assignment set $\mathcal A_q$, initialize $F_0(0)=0$ and $F_0(z)=+\infty$ elsewhere. Then
\[
 F_q(z)=\min_{a\in\mathcal A_q}\{F_{q-1}(z-g_q(a))+c_q(a)\}.
\]
The last action partitions all assignments, which proves the recurrence. At total budget $B$, choose the largest $z$ with $F_n(z)\le B$. Under per-question caps take the best feasible gain on each question separately.

We minimize $\sum_q(c_q-b_q)_+$ subject to the original total cap and a shared score at least as high as the original. The local optimum needs two additional successes. Switching to shared continuation on code 37 and math 438 increases the respective allowances from 1,705 to 1,812 and from 1,283 to 1,390. Each adds one success. The two cheapest single gains each require 107 tokens of allowance, and the only double gain requires 1,056. Enumerating all $2^9$ useful combinations confirms the minimum. This transfer is relative to local caps, not the cost of generating two more correct answers.

\section{External data and scoring}\label{app:external}
The math panel includes AIME 2025 I/II (30), AIME 2026 I/II (30) and HMMT February 2025 (12). Integer answers and source information were recorded per item. HMMT dates were inferred from the numbering. The 72 code tasks are standard-input problems from LiveCodeBench release v6~\cite{lcb}. They have 36 tests at minimum and 43 at the median. The grader compares standard output after stripping trailing whitespace. Only 7B was evaluated on this panel.

The chosen contests postdate the January 20, 2025 public checkpoint revision. Screening against 14,396 historical and project questions plus MATH, HumanEval and MBPP used normalized exact matching, character 8-grams, BM25 and number-masked variants. No exact duplicates were found. Manual review attributed 16 flagged math items to shared phrasing or related problem families. This process does not exclude prior exposure to similar problems.

The comparison arms were continuation, the original proposal, the exchanged proposal and the 512-token cap. The two sampled trajectories were retained for every problem. Four fixed stops coincided with an existing action and used its grade, leaving 284 separately recorded fixed stops. Table~\ref{tab:caps} counts stored records. The math scoring sensitivity analysis uses the first complete boxed integer. It reproduces the original exchange contrasts and candidate maxima. The code parser extracts a program and checks its syntax before testing it.

\begin{table}[!htbp]
\centering\small
\caption{Recorded branches in the external evaluation. Reasoning caps refer to unmodified continuations. Other branches include reused results.}\label{tab:caps}
\begin{tabular*}{\linewidth}{@{\extracolsep{\fill}}lrrr@{}}
\toprule
Domain and arms & Records & Reasoning cap & Answer cap\\\midrule
Math, continuation &144&140&136\\
Math, other &403&---&398\\
Code, continuation &144&126&144\\
Code, other &364&---&364\\
\bottomrule
\end{tabular*}
\end{table}

\begin{table}[!htbp]
\centering\small
\caption{External contrasts in percentage points with paired 95\% bootstrap intervals. Each domain has 72 questions and 144 traces. Scores compare early stopping with continuation and original with exchanged times, respectively.}\label{tab:extci}
\begin{tabular*}{\linewidth}{@{\extracolsep{\fill}}lrrrr@{}}
\toprule
Domain & Recovered & Lost & $\widehat\Delta_{\rm stop}$ (95\% CI) & $\widehat\Delta_{\rm swap}$ (95\% CI)\\\midrule
Math &2&6&$-2.78~[-7.64,1.39]$&$+2.08~[0.00,4.86]$\\
Code &3&4&$-0.69~[-3.47,2.08]$&$0.00~[-3.47,3.47]$\\
\bottomrule
\end{tabular*}
\end{table}

For the primary exchange, a trace with no trigger of its own uses its continuation grade. If those receivers contribute zero while staying in the denominator, the overall estimate is $+0.69$ pp ($[-1.04,2.78]$), compared with $+1.04$ pp under the primary definition. We adopted the exploratory 30\% and 70\% saturation thresholds after inspecting the first eight programming questions. The protocol records the amendment history, and an independently timestamped freeze version is unavailable.

\section{Partial identification of the cue effect}\label{app:cue}
The 4B development analysis uses the unadapted base checkpoint. The fixed policies have a 512-token thinking cap and 256 answer tokens. For a forced handoff, $A$ starts the answer window with no inserted tokens and $B$ first feeds \cue{}. Under $C$, a separate detector can end thinking early and uses the same closing cue. It observes repetition and hidden-state stagnation from a minimum of 160 tokens. Natural closure is allowed. The adaptive uncued arm $D$ would start the same answer window at $C$'s handoff without injection.

\begin{table}[!htbp]
\centering\small
\caption{Joint 4B grades by domain and by whether the adaptive policy handed off earlier than the fixed cap.}\label{tab:cue}
\begin{tabular*}{\linewidth}{@{\extracolsep{\fill}}ccc rrrr@{}}
\toprule
& & & \multicolumn{2}{c}{Math} & \multicolumn{2}{c}{Code}\\
\cmidrule(lr){4-5}\cmidrule(lr){6-7}
$A$ & $B$ & $C$ & Same & Earlier & Same & Earlier\\\midrule
0&0&0&1&0&6&15\\
0&0&1&0&0&0&2\\
0&1&0&0&0&0&4\\
0&1&1&6&4&8&13\\
1&0&0&1&0&0&0\\
1&1&1&33&19&10&6\\
\bottomrule
\end{tabular*}
\end{table}

Switching from $A$ to $C$ corrected 33 errors and lost one correct answer (Table~\ref{tab:cue}). Among rescues, returning to $B$ loses precisely two successes. To reason about $D$, assume that on the 65 unchanged handoffs the detector has no additional effect, so $D=A$. On these questions $A$ is correct 44 times and $C$ is correct 57 times. The recorded cued answers agree after trimming whitespace. This checks the observed arms but cannot verify the missing one.

\begin{figure}[!htbp]
\centering
\includegraphics[width=\linewidth]{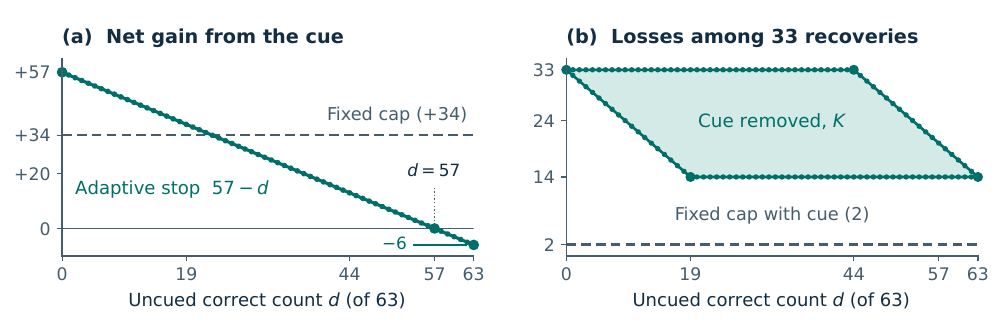}
\caption{Sensitivity to the unobserved adaptive policy without a closing cue on the 4B development set. The horizontal axis varies the assumed number correct among the 63 earlier handoffs, holding $D=A$ on the other 65. (a) Change in correct answers over all 128 questions when adding the cue. (b) Feasible counts of recoveries lost on removing the cue. Shading denotes identification bounds. Dashed lines give the observed fixed-cap comparisons, $B-A$ in (a) and losses on reverting from $C$ to $B$ among the 33 recoveries in (b).}
\label{fig:cue}
\end{figure}

Let $d$ count correct $D$ outcomes among the 63 changed handoffs. The overall cue gain at adaptive handoffs is $101-(44+d)=57-d$. It ranges from $-6$ to $+57$. Let $K$ count rescues that would be lost under $D$. Fourteen occur at unchanged handoffs. For the other 19 rescues, intersect their set with the $63-d$ missing-arm errors. The ordinary fixed-margin bounds~\cite{bounds} give
\[
 14+\max(0,19-d)\ \le K\le\ 14+\min(19,63-d).
\]
Figure~\ref{fig:cue} shows why the full set and the recovered subset lead to different conclusions. At $d=57$ the two adaptive policies have equal totals, although removing the cue would lose between 14 and 20 of the 33 recoveries. Each feasible integer in the shaded region can be attained by a completion of the missing grades. If at most $h$ of the 65 unchanged handoffs violate consistency, the lower bound over all $d$ becomes $\max(0,14-h)$. It exceeds the two losses under $B$ for $h\le11$.

\FloatBarrier

\section{Selection thresholds and sensitivity}\label{app:selection}
Suppose $A$ traces succeed under every candidate and $M$ have both a correct and an incorrect candidate. A selector obtains $A$ successes plus any successes on the $M$ disagreements. To exceed $B$ baseline successes it needs at least $B+1-A$ successes on these disagreements. For the external data $B=24$ (Table~\ref{tab:thresholds}). For randomized selection, taking expectations in Equation~\eqref{eq:selector} replaces the realized miss count by its expectation.

\begin{table}[!htbp]
\centering\small
\caption{Required successes among traces with mixed candidate grades to beat 24 correct continuations.}\label{tab:thresholds}
\begin{tabular*}{\linewidth}{@{\extracolsep{\fill}}lrrrrrr@{}}
\toprule
Candidates & All right & All wrong & Disagree & $G$ & $L$ & Wins needed\\\midrule
Pair &12&265&11&6&7&Infeasible (13 required)\\
Pair plus 512 &11&261&16&10&7&14 of 16\\
\bottomrule
\end{tabular*}
\end{table}

If every new error costs $\lambda\ge0$ units and each rescue earns one, the maximum net value is $G-\lambda L$. At equal domain weights the three-candidate maximum is nonpositive for $\lambda\ge10/7$. These unconstrained upper bounds remain necessary under a resource cap.

Let $p$ be the weight assigned to math, holding empirical results inside each domain fixed. The best candidate gains over continuation are $-4/144$ on math and $3/144$ on code, increasing to $7/144$ on code with Fixed 512. The weighted upper bounds are $(3-7p)/144$ and $(7-11p)/144$. They can be positive only for $p<3/7$ and $p<7/11$, respectively. These estimates condition on the observed within-domain results.

We sum the two signed best-minus-baseline differences on each question and resample 72 questions per domain with replacement. Convolving the two empirical sum distributions gives the bootstrap percentiles without simulation. The central 95\% intervals are $[-8,6]$ and $[-5,11]$ correct outputs, respectively, or $[-2.78,2.08]$ and $[-1.74,3.82]$ percentage points. Both include zero. These exploratory intervals condition on the two recorded seeds and do not cover new detectors, grading rules or populations.

\section{Retrospective evaluation of a trial answer}\label{app:resume}
We evaluated a trial-answer rule on archived grades and parse outcomes. It accepts an extracted mathematical value or a nonempty program with valid Python syntax, as checked by \texttt{ast.parse}. If the rule rejects a trial, the offline analysis takes the archived continuation grade, modeling resumption from the original decoding and random number generator states. A trace follows its continuation whenever the detector has not triggered before the reasoning cap.

\Needspace{11\baselineskip}
\begin{proposition}[Rejection by a necessary condition]\label{prop:reject}
Let $s,b$ be the binary grades of a trial and its continuation. Let $v$ indicate a passed check. If $s\le v$ and a rejection restores the original continuation, the grade $r$ of the resulting rule satisfies
\begin{equation}
 r=s+(1-v)b,\qquad \max(s,b)-r=vb(1-s).
 \label{eq:reject}
\end{equation}
\end{proposition}
\begin{proof}
The rule returns $vs+(1-v)b$. The condition $s\le v$ implies $vs=s$. Substituting and using $\max(s,b)=s+b-sb$ gives both equalities.
\end{proof}
The rule retains every correct trial. It can still lose a correct continuation when the trial passes the check but is wrong. For the 512-token trial this occurred zero times on the external set (Table~\ref{tab:resume}).

\begin{table}[!htbp]
\centering\small
\caption{Retrospective replay on 144 traces per domain. The trial column includes untriggered continuations. Best takes the higher grade of the trial and continuation. Token changes are relative to continuation.}\label{tab:resume}
\begin{tabular*}{\linewidth}{@{\extracolsep{\fill}}llrrrrrr@{}}
\toprule
Trial rule & Domain & Base & Trial & Resumed & Rule & Best & Token change\\\midrule
Own & Math &8&4&113&10&10&$+27{,}947$\\
Own & Code &16&15&53&18&19&$-3{,}276$\\
Fixed 512 & Math &8&0&143&8&8&$+35{,}034$\\
Fixed 512 & Code &16&19&100&20&20&$-28{,}892$\\
\bottomrule
\end{tabular*}
\end{table}

With trial lengths $t$ for reasoning and $a$ for answering, and continuation length $c$, acceptance saves $c-t-a$ tokens. Rejection adds $a$ tokens under exact state reuse. Online latency also includes cues, delimiters, snapshots, parsing and restoration.

On code, Fixed 512 accepted 44 trials and discarded $100\times256$ answer tokens. Token use fell from 318,133 to 289,241 ($-9.08\%$). The rule retained all 16 continuation successes and recovered four answers on four questions (two-sided question sign test $p=0.125$). On math, it accepted one trial, which was incorrect, and token use rose from 329,687 to 364,721 ($+10.63\%$). Across both domains the replay yielded 28 correct outputs versus 24 for continuation at $+0.95\%$ tokens. Both math extraction rules gave the same counts.

\Needspace{14\baselineskip}
\section{Data and code availability}\label{app:availability}
The companion archive provides development and external tables, grouped 4B cue counts, timing summaries and checksums (Table~\ref{tab:files}). Replication uses archived grades and aggregate deployment and implementation checks.

\begin{table}[!htbp]
\centering\small\renewcommand{\arraystretch}{1.03}
\caption{Analysis and plotting scripts under \texttt{src/reproducibility/}.}\label{tab:files}
\begin{tabular*}{\linewidth}{@{\extracolsep{\fill}}ll@{}}
\toprule
Script & Scope\\\midrule
\path{reproduce_results.py} & Development exchanges and bootstrap intervals\\
\path{reproduce_heldout144.py} & External scores and saturation counts\\
\path{verify_limits.py} & Budget optima, candidate and cue bounds\\
\path{selection.py} & Selection thresholds and stratified intervals\\
\path{fallback.py} & Rejection decisions and token costs\\
\path{verify_controls.py} & Development control means and medians\\
\path{figure_cue.py} & All 64 cases and the plot in Figure~\ref{fig:cue}\\
\bottomrule
\end{tabular*}
\end{table}
\FloatBarrier
\end{document}